\documentclass[a4paper,12pt]{article}
\usepackage{publication}
\usepackage{amsmath,amssymb,graphicx,fontspec,adjustbox,needspace}
\newcounter{articlethm}
\newcounter{articlerem}
\begin{document}
\begin{center}\LARGE\bfseries A Laboratory Model for Studying\\ a Simplified Transformer\end{center}

\begin{center}Natan Kruglyak\\ Department of Mathematics\\ Linköping University, Linköping, Sweden\end{center}

\subsection*{Abstract}

\begin{quote}A Transformer used in practice is a complex model with many interacting components. This makes it difficult to understand what each component does and how the model learns to solve a task. To study these questions, we propose a laboratory model: a simplified Transformer applied to a test problem that is simple enough to examine in detail. The simplified Transformer used here has neither softmax in the attention mechanism nor normalization layers. The problem is to find a prescribed motif in a cyclic binary text and mark all positions at which it occurs. In this setting, we construct an explicit solution and show how positional attention and a feed-forward network work together. We also study conditions on the positional coefficients, extend the construction to several motifs, and examine what can happen during learning.\end{quote}

\begin{quote}The extension of this construction to texts over a finite alphabet with more than two letters will be presented in a subsequent paper.\end{quote}

\section*{Introduction}

Transformers were developed to solve difficult problems [1]. Their behaviour comes from the interaction of many components: attention heads, blocks, feed-forward networks, softmax, and normalization. When a trained model solves a task, it can be very difficult to understand which algorithm it has found and what each component contributes.

One way to approach this question is to begin with a simple task and a simplified Transformer. We can then examine individual components and, step by step, ask what happens when other components are added. The goal is a kind of laboratory model: simple enough for us to see and check what happens, yet close enough to a Transformer to raise meaningful questions about its operation and training.

A related approach was used by Bhattamishra et al. [5], who studied Transformers on formal-language problems. They combined theoretical constructions with experiments and examined the roles of different components, including self-attention and positional encoding.

Here the task is to construct a positional map of a motif in a cyclic binary text. Motifs also arise in the study of biological sequences. For example, Jensen et al. [3] review statistical approaches to discovering regulatory motifs, while Zhang and Zaki [4] study algorithms for finding structured motifs whose parts may be separated by gaps of variable length. Our aim here is different: we use a simple binary motif as a test problem for understanding a Transformer. In our setting, a motif prescribes letters at certain relative positions; its map marks every position at which those letters occur as required. The task is simple enough that the answer can be checked exactly, but it is not obvious from the formulas of a Transformer how it can produce the map.

If the motif is known in advance, an ordinary program can find its occurrences directly. In many practical problems, however, the relevant patterns are not known beforehand. A trainable model receives examples and may learn which patterns matter for the task. Our construction shows that a simplified Transformer can represent an exact positional map for a prescribed motif. This existence result does not, by itself, guarantee that training will find the construction.

The construction makes two parts of the computation particularly visible. The positional part of attention collects information from the required relative positions. The FFN then uses ReLU to select exact matches. We also examine what happens during training: from some initial parameters the model approaches a solution, while from others it can approach a zero predictor.

A related construction for texts over a finite alphabet with more than two letters will be presented in a subsequent paper.

Many questions remain open in this laboratory setting. What does the content-dependent part of attention contribute? What roles do additional blocks, softmax, and normalization play? The present model does not answer these questions, but it provides a starting point for studying them one at a time.

The paper is organized as follows. Section 1 defines motifs and their positional maps, and Section 2 describes the simplified architecture. Section 3 constructs a Transformer for one motif; Section 4 proves necessity of the corresponding conditions on the positional kernel for the fixed architecture. Section 5 extends the construction to several motifs and several heads. Section 6 discusses several scenarios observed during training.

\section*{1. Positional motif maps}

Consider a cyclic binary text

\begin{center}\begin{adjustbox}{max width=\linewidth}$\displaystyle x=(x_{0}, \ldots , x_{L-1}), \quad  x_{i}\in\{A,B\}.$\end{adjustbox}\end{center}

We use a cyclic text to simplify the theoretical analysis: it avoids a separate treatment of the beginning and the end of the sequence.

All indices are taken modulo L. A motif of length K$\leq$L is a word

\begin{center}\begin{adjustbox}{max width=\linewidth}$\displaystyle m=(m_{0}, \ldots , m_{K-1}), \quad  m_{r}\in\{A,B,*\}.$\end{adjustbox}\end{center}

The symbol \ensuremath{{*}} means that there is no requirement on the letter at this position: it may be either A or B. The prescribed positions form

\begin{center}\begin{adjustbox}{max width=\linewidth}$\displaystyle \operatorname{supp}(m)=\{r\in\{0,\ldots ,K-1\}:m_{r}\ne*\}, \quad  k_{m}=|\operatorname{supp}(m)|.$\end{adjustbox}\end{center}

Here K is the length of the motif, including unrestricted positions, while k\textsubscript{m} is the number of prescribed positions. To determine whether the motif starts at a position i, we need to check the letters at these prescribed positions: each must agree with the corresponding letter of the motif. The unrestricted positions can contain either letter. Thus m starts at i when

\begin{center}\begin{adjustbox}{max width=\linewidth}$\displaystyle x_{i+r}=m_{r} \quad  \text{ for every } r\in \operatorname{supp}(m).$\end{adjustbox}\end{center}

For a fixed text x and motif m, its positional map is defined by

\begin{center}\begin{adjustbox}{max width=\linewidth}$\displaystyle M_{m}(x)_{i}=1 \text{ if } m\text{ starts at }i; \quad  M_{m}(x)_{i}=0 \text{ otherwise }.$\end{adjustbox}\end{center}

For example, motif AB\ensuremath{{*}{*}}BA has K=6, supp(m)=\{0,1,4,5\}, and k\textsubscript{m}=4. Its map is one at i precisely when

\begin{center}\begin{adjustbox}{max width=\linewidth}$\displaystyle x_{i}=A, \quad  x_{i+1}=B, \quad  x_{i+4}=B, \quad  x_{i+5}=A.$\end{adjustbox}\end{center}

Occurrences may overlap. For example, if L=6, x=AAABBB, and m=AA, then

\begin{center}\begin{adjustbox}{max width=\linewidth}$\displaystyle (M_{m}(x)_{0},\ldots ,M_{m}(x)_{5})=(1,1,0,0,0,0).$\end{adjustbox}\end{center}

\Needspace{6\baselineskip}\refstepcounter{articlerem}\label{rem:1}\noindent\textbf{Remark \thearticlerem.}\par\nopagebreak

\begin{quote}\itshape A positional map shows whether the motif is present, where all its occurrences start, how many there are, and whether they overlap.\end{quote}

An ordinary program can construct such a map directly when the motif is given in advance. The point of the Transformer is different: in realistic tasks relevant local patterns are not specified beforehand, but must be learned from data together with the task.

\section*{2. Architecture of the simplified Transformer}

Here we describe the architecture of the simplified Transformer in the case of one head. Later, when we consider several motifs, we shall use several heads.

Our simplified Transformer uses neither softmax nor normalization layers. The following diagram shows the order of its computations.

We first describe the general architecture. Along the way, we illustrate its steps using a single example and the particular Transformer constructed in this paper. Each example or construction is marked below; afterwards, we return to the general architecture.

\begin{center}\includegraphics[width=0.88\linewidth,keepaspectratio]{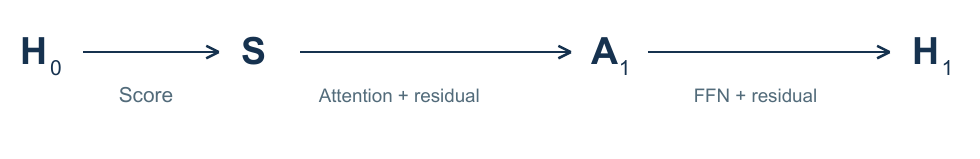}\end{center}

Here H\textsubscript{0} is the input to the block, and H\textsubscript{1} is its output. The score matrix S is used by attention to construct A\textsubscript{1}.

For simplicity, consider a cyclic text of length L. Its positions are numbered

\begin{center}\begin{adjustbox}{max width=\linewidth}$\displaystyle 0, 1, \ldots , L-1.$\end{adjustbox}\end{center}

All indices are taken modulo L: position L is position 0, position L+1 is position 1, and so on. Thus it is convenient to regard the text as arranged on a circle.

\noindent\textbf{Our example.}\par\nopagebreak

To make the formulas concrete, throughout this section we use the cyclic text x=AABBBB of length L=6. Its positions are 0, 1, 2, 3, 4, 5; position 6 is again position 0.

Take the motif m=AA\ensuremath{{*}}B. It starts at position 0: positions 0 and 1 are A and position 3 is B, while position 2 is unrestricted. It does not start at any other position, so its positional map is

\begin{center}\begin{adjustbox}{max width=\linewidth}$\displaystyle M_{m}(x)=(1,0,0,0,0,0).$\end{adjustbox}\end{center}

\noindent\textbf{Returning to the general architecture.}\par\nopagebreak

At the input to the Transformer, every position i has a representation vector h\textsubscript{i} of dimension d. We store these vectors as rows of the matrix

\begin{center}\begin{adjustbox}{max width=\linewidth}$\displaystyle H_{0} \in \mathbb{R}^{L \times d}.$\end{adjustbox}\end{center}

Row i of H\textsubscript{0} is h\textsubscript{i}. For the moment H\textsubscript{0} is arbitrary; a concrete binary representation will be specified below.

\noindent\textbf{Our example.}\par\nopagebreak

For our example, we choose d=5. We use row vectors e\textsubscript{1}=(1,0,0,0,0) for A and e\textsubscript{2}=(0,1,0,0,0) for B. For our text, H\textsubscript{0} is a 6$\times$5 matrix:

\begin{center}\begin{adjustbox}{max width=\linewidth}\begin{tabular}{|c|c|c|c|c|c|c|}\hline

position & letter & coordinate 1 & coordinate 2 & coordinate 3 & coordinate 4 & coordinate 5 \\ \hline

0 & A & 1 & 0 & 0 & 0 & 0 \\ \hline

1 & A & 1 & 0 & 0 & 0 & 0 \\ \hline

2 & B & 0 & 1 & 0 & 0 & 0 \\ \hline

3 & B & 0 & 1 & 0 & 0 & 0 \\ \hline

4 & B & 0 & 1 & 0 & 0 & 0 \\ \hline

5 & B & 0 & 1 & 0 & 0 & 0 \\ \hline

\end{tabular}\end{adjustbox}\end{center}

The first two coordinates record the letter. Coordinates 3 and 4 will hold information collected by attention; coordinate 5 will hold the output.

We can picture these rows as six vectors arranged on a circle. At every position containing A, the vector is e\textsubscript{1}; at every position containing B, it is e\textsubscript{2}. The matrix H\textsubscript{0} is simply a way of writing these six vectors, one row for each position.

\noindent\textbf{Returning to the general architecture.}\par\nopagebreak

One attention head is specified by matrices

\begin{center}\begin{adjustbox}{max width=\linewidth}$\displaystyle W_{Q} \in \mathbb{R}^{d \times d_{k}}, \quad  W_{K} \in \mathbb{R}^{d \times d_{k}}, \quad  W_{V} \in \mathbb{R}^{d \times d}.$\end{adjustbox}\end{center}

First, query, key, and value are formed:

\begin{center}\begin{adjustbox}{max width=\linewidth}$\displaystyle Q=H_{0}W_{Q}, \quad  K=H_{0}W_{K}, \quad  V=H_{0}W_{V}.$\end{adjustbox}\end{center}

\begin{center}\begin{adjustbox}{max width=\linewidth}$\displaystyle Q,K \in \mathbb{R}^{L \times d_{k}}, \quad  V \in \mathbb{R}^{L \times d}.$\end{adjustbox}\end{center}

The matrices Q and K calculate interactions between positions, while V contains the information that positions pass to one another. Write v\textsubscript{j} for row j of V.

\noindent\textbf{Our example.}\par\nopagebreak

For our construction we choose d\textsubscript{k}=1 and W\textsubscript{Q}=W\textsubscript{K}=0. Therefore Q and K are 6$\times$1 zero columns. We choose W\textsubscript{V} to send e\textsubscript{1} to e\textsubscript{3} and e\textsubscript{2} to e\textsubscript{4}; its remaining rows are zero:

\begin{center}\begin{adjustbox}{max width=\linewidth}\begin{tabular}{|c|c|c|c|c|c|}\hline

W\_V & coordinate 1 & coordinate 2 & coordinate 3 & coordinate 4 & coordinate 5 \\ \hline

row 1 & 0 & 0 & 1 & 0 & 0 \\ \hline

row 2 & 0 & 0 & 0 & 1 & 0 \\ \hline

row 3 & 0 & 0 & 0 & 0 & 0 \\ \hline

row 4 & 0 & 0 & 0 & 0 & 0 \\ \hline

row 5 & 0 & 0 & 0 & 0 & 0 \\ \hline

\end{tabular}\end{adjustbox}\end{center}

Consequently V has six rows: e\textsubscript{3}, e\textsubscript{3}, e\textsubscript{4}, e\textsubscript{4}, e\textsubscript{4}, e\textsubscript{4}.

The value matrix W\textsubscript{V} changes the vector at each position. It sends e\textsubscript{1}, the vector representing A, to e\textsubscript{3}, and e\textsubscript{2}, the vector representing B, to e\textsubscript{4}. We obtain a new collection of six vectors on the same circle. Their rows form V=H\textsubscript{0}W\textsubscript{V}.

\noindent\textbf{Returning to the general architecture.}\par\nopagebreak

Relative positions can be incorporated into self-attention in different ways; see, for example, Shaw et al. [2]. Here we use a simpler scalar addition depending only on the relative displacement. It is given by a vector $\rho$=($\rho$\textsubscript{0}, …, $\rho$\textsubscript{L−1}) and a matrix R\textsubscript{$\rho$}:

\begin{center}\begin{adjustbox}{max width=\linewidth}$\displaystyle R_{\rho} \in \mathbb{R}^{L \times L}, \quad  (R_{\rho})_{ij}=\rho_{(j-i)\bmod L}.$\end{adjustbox}\end{center}

Thus the entry in row i and column j depends only on the circular distance from i to j. Define the content part of the score matrix by

\begin{center}\begin{adjustbox}{max width=\linewidth}$\displaystyle S^{QK}=QK^{T}.$\end{adjustbox}\end{center}

The full score matrix is

\begin{center}\begin{adjustbox}{max width=\linewidth}$\displaystyle S=S^{QK}+R_{\rho}, \quad  S_{ij}=S^{QK}_{ij}+\rho_{(j-i)\bmod L}.$\end{adjustbox}\end{center}

The first term measures the compatibility of the contents of positions i and j; the second supplies their relative position.

In an ordinary Transformer, softmax is applied to a normalized score matrix. Our simplified model does not use softmax. We define the attention increment by

\begin{center}\begin{adjustbox}{max width=\linewidth}$\displaystyle \Delta_{att}=SV.$\end{adjustbox}\end{center}

Thus row i is

\[\Delta_{\mathrm{att},i}=\sum_{j=0}^{L-1}S_{ij}v_j.\]

The first residual connection gives

\begin{center}\begin{adjustbox}{max width=\linewidth}$\displaystyle A_{1}=H_{0}+\Delta_{att}.$\end{adjustbox}\end{center}

In the picture of vectors on a circle, attention collects value vectors from the positions around the circle. At position i, the entries in row i of S determine the weight of each value vector. The residual connection then adds the resulting attention increment to the original vector h\textsubscript{i}. In this way we obtain another vector at each position; these new vectors are the rows of A\textsubscript{1}.

If a\textsubscript{i} denotes row i of A\textsubscript{1}, then

\[a_i=h_i+\sum_{j=0}^{L-1}S_{ij}v_j.\]

\noindent\textbf{The case used in this paper.}\par\nopagebreak

In what follows, we use the case W\textsubscript{Q}=W\textsubscript{K}=0. Then Q=K=0, and hence

\begin{center}\begin{adjustbox}{max width=\linewidth}$\displaystyle S^{QK}=0, \quad  S=R_{\rho}, \quad  S_{ij}=\rho_{(j-i)\bmod L}.$\end{adjustbox}\end{center}

The score matrix is then purely positional:

\[R_{\rho}=\begin{pmatrix}\rho_0&\rho_1&\rho_2&\cdots&\rho_{L-1}\\\rho_{L-1}&\rho_0&\rho_1&\cdots&\rho_{L-2}\\\vdots&\vdots&\vdots&\ddots&\vdots\\\rho_1&\rho_2&\rho_3&\cdots&\rho_0\end{pmatrix}.\]

Each successive row is a cyclic shift of the preceding row. In this case

\[a_i=h_i+\sum_{j=0}^{L-1}(\rho_{(j-i)\bmod L})\,v_j.\]

\noindent\textbf{Our example.}\par\nopagebreak

For our example with text x=AABBBB and motif AA\ensuremath{{*}}B, let us look at the contribution from one position j in our construction. If that position contains the letter A, then v\textsubscript{j}=e\textsubscript{3}; if it contains the letter B, then v\textsubscript{j}=e\textsubscript{4}. Thus

\begin{center}\begin{adjustbox}{max width=\linewidth}$\displaystyle (\rho_{(j-i)\bmod L})\,v_{j}=(\rho_{(j-i)\bmod L})\,e_{3} \quad  \text{ if } x_{j}=A,$\end{adjustbox}\end{center}

\begin{center}\begin{adjustbox}{max width=\linewidth}$\displaystyle (\rho_{(j-i)\bmod L})\,v_{j}=(\rho_{(j-i)\bmod L})\,e_{4} \quad  \text{ if } x_{j}=B.$\end{adjustbox}\end{center}

Thus each occurrence of the letter A sends a weighted copy of e\textsubscript{3}, and each occurrence of the letter B sends a weighted copy of e\textsubscript{4}. Adding all of these contributions to h\textsubscript{i} gives

\begin{center}\begin{adjustbox}{max width=\linewidth}$\displaystyle a_{i}=h_{i}+ (\sum_{j:x_{j}=A}\rho_{(j-i)\bmod L})e_{3} + (\sum_{j:x_{j}=B}\rho_{(j-i)\bmod L})e_{4}.$\end{adjustbox}\end{center}

For the motif AA\ensuremath{{*}}B take $\rho$=(1,1,0,−1,0,0). The two A positions receive +1, the B position receives −1, and the unrestricted position receives 0. Then S=R\textsubscript{$\rho$} is:

\begin{center}\begin{adjustbox}{max width=\linewidth}\begin{tabular}{|c|c|c|c|c|c|c|}\hline

S & 0 & 1 & 2 & 3 & 4 & 5 \\ \hline

0 & 1 & 1 & 0 & −1 & 0 & 0 \\ \hline

1 & 0 & 1 & 1 & 0 & −1 & 0 \\ \hline

2 & 0 & 0 & 1 & 1 & 0 & −1 \\ \hline

3 & −1 & 0 & 0 & 1 & 1 & 0 \\ \hline

4 & 0 & −1 & 0 & 0 & 1 & 1 \\ \hline

5 & 1 & 0 & −1 & 0 & 0 & 1 \\ \hline

\end{tabular}\end{adjustbox}\end{center}

For example, row 5 uses positions 5, 0 and 2, reflecting the cyclic boundary. The third coordinate of a\textsubscript{i} is the weighted sum of the A indicators, and the fourth is the weighted sum of the B indicators. The weights can be negative. The six rows of A\textsubscript{1} are:

\begin{center}\begin{adjustbox}{max width=\linewidth}\begin{tabular}{|c|c|c|c|c|c|}\hline

position & 1 & 2 & 3 & 4 & 5 \\ \hline

0 & 1 & 0 & 2 & −1 & 0 \\ \hline

1 & 1 & 0 & 1 & 0 & 0 \\ \hline

2 & 0 & 1 & 0 & 1 & 0 \\ \hline

3 & 0 & 1 & −1 & 2 & 0 \\ \hline

4 & 0 & 1 & −1 & 2 & 0 \\ \hline

5 & 0 & 1 & 1 & 0 & 0 \\ \hline

\end{tabular}\end{adjustbox}\end{center}

\noindent\textbf{Returning to the general architecture.}\par\nopagebreak

\subsection*{The feed-forward network and the output H\textsubscript{1}}

The same feed-forward network is applied independently to every row a\textsubscript{i} of A\textsubscript{1}. Its first map is affine and its second map is linear. Let the inner dimension be d\textsubscript{ff}:

\begin{center}\begin{adjustbox}{max width=\linewidth}$\displaystyle W_{1} \in \mathbb{R}^{d \times d_{ff}}, \quad  \beta \in \mathbb{R}^{d_{ff}}, \quad  W_{2} \in \mathbb{R}^{d_{ff} \times d}.$\end{adjustbox}\end{center}

\[
\text{input row }a
\;\underset{aW_1+\beta}{\longrightarrow}\;
\text{preactivation }z
\;\underset{\mathrm{ReLU}}{\longrightarrow}\;
\text{ReLU output }r
\;\underset{rW_2}{\longrightarrow}\;
\text{FFN increment}
\]

Thus

\begin{center}\begin{adjustbox}{max width=\linewidth}$\displaystyle z_{i}=a_{i}W_{1}+\beta, \quad  r_{i}=\operatorname{ReLU}(z_{i}).$\end{adjustbox}\end{center}

For all positions at once, the rows z\textsubscript{i} form the matrix Z and the rows r\textsubscript{i} form U. Thus

\begin{center}\begin{adjustbox}{max width=\linewidth}$\displaystyle Z=A_{1}W_{1}+1_{L}\beta, \quad  U=\operatorname{ReLU}(Z).$\end{adjustbox}\end{center}

In general, $\beta$=($\beta$\textsubscript{1}, …, $\beta$\textsubscript{d\textsubscript{ff}}) is a row vector. The same bias row is added at every position. Here 1\textsubscript{L} is the L$\times$1 column of ones, so 1\textsubscript{L}$\beta$ is the L$\times$d\textsubscript{ff} matrix whose every row equals $\beta$.

In what follows, we use the case d\textsubscript{ff}=1 for the one-motif construction. In this case, $\beta$ is a single number. The bias added to all positions is then the column $\beta$1\textsubscript{L}: the same constant $\beta$ appears in every row.

Both Z and U have size L$\times$d\textsubscript{ff}. The product UW\textsubscript{2} has size L$\times$d, the same size as A\textsubscript{1}, and the second residual connection gives

\begin{center}\begin{adjustbox}{max width=\linewidth}$\displaystyle H_{1}=A_{1}+UW_{2}.$\end{adjustbox}\end{center}

For each position i, the second residual connection gives

\begin{center}\begin{adjustbox}{max width=\linewidth}$\displaystyle h_{i}^{(1)}=a_{i}+r_{i}W_{2}.$\end{adjustbox}\end{center}

Here h\textsubscript{i}\textsuperscript{(1)} is row i of the output matrix H\textsubscript{1}.

\noindent\textbf{Our example.}\par\nopagebreak

For our example, the text is x=AABBBB and the motif is AA\ensuremath{{*}}B. We have L=6, d=5 and d\textsubscript{ff}=1. Therefore Z and U are 6$\times$1 columns, W\textsubscript{1} has size 5$\times$1, W\textsubscript{2} has size 1$\times$5, and UW\textsubscript{2} and H\textsubscript{1} both have size 6$\times$5.

In our example let d\textsubscript{ff}=1, W\textsubscript{1}=(0,0,1,−1,0)\textsuperscript{T}, $\beta$=−2 and W\textsubscript{2}=(0,0,0,0,1). The first map takes coordinate 3 minus coordinate 4, and then subtracts 2. For the six rows above we obtain

\begin{center}\begin{adjustbox}{max width=\linewidth}$\displaystyle Z=(1,-1,-3,-5,-5,-1)^{T}, \quad  U=(1,0,0,0,0,0)^{T}.$\end{adjustbox}\end{center}

At position 0, the three prescribed letters match AA\ensuremath{{*}}B, so z\textsubscript{0}=2−(−1)−2=1. ReLU keeps the positive value and replaces negative values by zero. W\textsubscript{2} places the result in coordinate 5, and the residual connection leaves the first four coordinates unchanged. The resulting 6$\times$5 matrix H\textsubscript{1} is:

\begin{center}\begin{adjustbox}{max width=\linewidth}\begin{tabular}{|c|c|c|c|c|c|}\hline

position & 1 & 2 & 3 & 4 & 5 \\ \hline

0 & 1 & 0 & 2 & −1 & 1 \\ \hline

1 & 1 & 0 & 1 & 0 & 0 \\ \hline

2 & 0 & 1 & 0 & 1 & 0 \\ \hline

3 & 0 & 1 & −1 & 2 & 0 \\ \hline

4 & 0 & 1 & −1 & 2 & 0 \\ \hline

5 & 0 & 1 & 1 & 0 & 0 \\ \hline

\end{tabular}\end{adjustbox}\end{center}

Its fifth column is (1,0,0,0,0,0): exactly the positional map of AA\ensuremath{{*}}B for this text.

\section*{3. Theorem on sufficiency}

In this section we prove the following theorem, which shows that one attention head and one Transformer block suffice to construct the exact positional map of any fixed binary motif.

\Needspace{8\baselineskip}\refstepcounter{articlethm}\label{thm:1}\noindent\textbf{Theorem \thearticlethm.}\par\nopagebreak

\begin{quote}\itshape Fix L and let m be a binary motif of length K$\leq$L with |supp(m)|$\geq$2. There exists a one-head, one-block simplified Transformer with representation dimension d=5 and W\textsubscript{Q}=W\textsubscript{K}=0 such that, for every cyclic binary text x of length L, the fifth coordinate of row i of H\textsubscript{1}(x) is the positional map of m:\end{quote}

\begin{center}\begin{adjustbox}{max width=\linewidth}$\displaystyle (H_{1}(x))_{i,5}=M_{m}(x)_{i}.$\end{adjustbox}\end{center}

\noindent\textbf{Proof.}\par\nopagebreak

Let the motif have the form

\begin{center}\begin{adjustbox}{max width=\linewidth}$\displaystyle m=(m_{0},\ldots ,m_{K-1}), \quad  m_{r}\in\{A,B,*\}.$\end{adjustbox}\end{center}

Its prescribed positions form supp(m). We use the construction from Section 2: A and B are represented by e\textsubscript{1} and e\textsubscript{2}, the score is purely positional, and the value map W\textsubscript{V} sends e\textsubscript{1} to e\textsubscript{3} and e\textsubscript{2} to e\textsubscript{4}.

For a fixed position i, define two numbers. The first adds the coefficients $\rho$\textsubscript{r} over the displacements r for which the text letter at position i+r is A; the second does the same for the positions containing B. All indices i+r are taken modulo L:

\[t_i=\sum_{\substack{0\le r<L\\x_{i+r}=A}}\rho_r.\]

\[u_i=\sum_{\substack{0\le r<L\\x_{i+r}=B}}\rho_r.\]

These are weighted sums, so their terms and values can be negative. As the attention calculation in Section 2 shows,
\[
a_i=h_i+(0,0,t_i,u_i,0).
\]
Thus, independently of whether $x_i$ is A or B, the third coordinate of $a_i$ is $t_i$, and the fourth is $u_i$.

For r$\in$supp(m), choose

\begin{center}\begin{adjustbox}{max width=\linewidth}$\displaystyle \rho_{r}>0 \text{ if } m_{r}=A, \quad  \rho_{r}<0 \text{ if } m_{r}=B,$\end{adjustbox}\end{center}

and set

\begin{center}\begin{adjustbox}{max width=\linewidth}$\displaystyle \rho_{r}=0 \quad  \text{ if } r\notin \operatorname{supp}(m).$\end{adjustbox}\end{center}

Put

\begin{center}\begin{adjustbox}{max width=\linewidth}$\displaystyle P=\sum_{r\in \operatorname{supp}(m)}|\rho_{r}|, \quad  m_{0}=\operatorname{min}_{r\in \operatorname{supp}(m)}|\rho_{r}|.$\end{adjustbox}\end{center}

We now examine the difference between the third and fourth coordinates:

\begin{center}\begin{adjustbox}{max width=\linewidth}$\displaystyle c_{i}=(a_{i})_{3}-(a_{i})_{4}.$\end{adjustbox}\end{center}

Consider one prescribed position r. If the text letter agrees with the motif, its contribution to c\textsubscript{i} is +|$\rho$\textsubscript{r}|: an A contributes its positive coefficient to the third coordinate, while a B contributes its negative coefficient to the fourth, which is subtracted. If the letter disagrees, the contribution is −|$\rho$\textsubscript{r}|. Positions outside the motif contribute zero.

If the motif starts at i, all prescribed letters agree. Therefore

\begin{center}\begin{adjustbox}{max width=\linewidth}$\displaystyle c_{i}=\sum_{r\in \operatorname{supp}(m)}|\rho_{r}|=P.$\end{adjustbox}\end{center}

If the motif does not start at i, at least one letter disagrees. Each disagreement changes one contribution from +|$\rho$\textsubscript{r}| to −|$\rho$\textsubscript{r}|, decreasing c\textsubscript{i} by 2|$\rho$\textsubscript{r}|. Since every prescribed |$\rho$\textsubscript{r}| is at least m\textsubscript{0}, we obtain

\begin{center}\begin{adjustbox}{max width=\linewidth}$\displaystyle c_{i}\leq P-2m_{0}.$\end{adjustbox}\end{center}

Take the FFN inner dimension to be one and choose

\begin{center}\begin{adjustbox}{max width=\linewidth}$\displaystyle W_{1}=(0,0,1,-1,0)^{T}, \quad  \beta=-(P-m_{0}).$\end{adjustbox}\end{center}

The multiplication is a row by a column. For either of the two possible rows of A\textsubscript{1},

\begin{center}\begin{adjustbox}{max width=\linewidth}$\displaystyle (1,0,t_{i},u_{i},0) \cdot  (0,0,1,-1,0)^{T} = t_{i}-u_{i},$\end{adjustbox}\end{center}

\begin{center}\begin{adjustbox}{max width=\linewidth}$\displaystyle (0,1,t_{i},u_{i},0) \cdot  (0,0,1,-1,0)^{T} = t_{i}-u_{i}.$\end{adjustbox}\end{center}

Thus W\textsubscript{1} reads the third coordinate minus the fourth, independently of the letter at i. After adding the bias, the single preactivation is

\begin{center}\begin{adjustbox}{max width=\linewidth}$\displaystyle z_{i}=a_{i}W_{1}+\beta=c_{i}-(P-m_{0}).$\end{adjustbox}\end{center}

Thus z\textsubscript{i}=m\textsubscript{0}>0 at a motif start and z\textsubscript{i}$\leq$−m\textsubscript{0}<0 elsewhere. Hence ReLU(z\textsubscript{i}) is m\textsubscript{0} at a motif start and zero otherwise.

Finally take

\begin{center}\begin{adjustbox}{max width=\linewidth}$\displaystyle W_{2}=(0,0,0,0,1/m_{0}).$\end{adjustbox}\end{center}

This map takes one number r\textsubscript{i}=ReLU(z\textsubscript{i}) as input and returns a five-dimensional row. Its matrix multiplication is

\begin{center}\begin{adjustbox}{max width=\linewidth}$\displaystyle r_{i} \cdot  (0,0,0,0,1/m_{0}) = (0,0,0,0,r_{i}/m_{0}).$\end{adjustbox}\end{center}

Its codomain is $\mathbb{R}$\textsuperscript{5}, but its output lies entirely in the one-dimensional space spanned by e\textsubscript{5}. Adding this row to a\textsubscript{i} gives

\begin{center}\begin{adjustbox}{max width=\linewidth}$\displaystyle h_{i}^{(1)}=(1,0,t_{i},u_{i},r_{i}/m_{0}) \quad  \text{ if } x_{i}=A,$\end{adjustbox}\end{center}

\begin{center}\begin{adjustbox}{max width=\linewidth}$\displaystyle h_{i}^{(1)}=(0,1,t_{i},u_{i},r_{i}/m_{0}) \quad  \text{ if } x_{i}=B.$\end{adjustbox}\end{center}

Therefore the fifth coordinate of the output is

\begin{center}\begin{adjustbox}{max width=\linewidth}$\displaystyle (H_{1}(x))_{i,5}=(1/m_{0})\operatorname{ReLU}(z_{i})=M_{m}(x)_{i}.$\end{adjustbox}\end{center}

For example, for AA\ensuremath{{*}}B in Section 2 we chose $\rho$=(1,1,0,−1,0,0). Then P=3 and m\textsubscript{0}=1. With zero, one, two, or three mismatches among the prescribed letters, c\textsubscript{i} is respectively 3, 1, −1, or −3. The bias $\beta$=−2 gives preactivations 1, −1, −3, or −5. ReLU keeps only the first value; W\textsubscript{2} puts it into the fifth coordinate.

\begin{flushright}$\square$\end{flushright}

\Needspace{6\baselineskip}\refstepcounter{articlerem}\label{rem:2}\noindent\textbf{Remark \thearticlerem.}\par\nopagebreak

\begin{quote}\itshape The proof shows that a fixed motif is not represented by a unique simplified Transformer. The coefficients $\rho$\textsubscript{r} may be chosen arbitrarily subject to the stated sign conditions on supp(m) and to $\rho$\textsubscript{r}=0 outside supp(m). For every such choice, the corresponding bias and output coefficient give the exact positional map. Thus even for one fixed motif, the space of correct simplified Transformers is already large.\end{quote}

\section*{4. Theorem on necessity}

The central point of the construction above was the condition imposed on the positional kernel $\rho$: its signs agree with the prescribed letters of the motif, and it vanishes outside supp(m). We now show that these conditions are necessary once the remaining part of the construction is fixed.

In the proof of the sufficiency theorem, we used a one-head, one-block Transformer of representation dimension 5 with

\begin{center}\begin{adjustbox}{max width=\linewidth}$\displaystyle W_{Q}=W_{K}=0,$\end{adjustbox}\end{center}

\begin{center}\begin{adjustbox}{max width=\linewidth}$\displaystyle e_{1}W_{V}=e_{3}, \quad  e_{2}W_{V}=e_{4},$\end{adjustbox}\end{center}

\begin{center}\begin{adjustbox}{max width=\linewidth}$\displaystyle W_{1}=(0,0,1,-1,0)^{T}.$\end{adjustbox}\end{center}

Under these assumptions, the following result holds.

\Needspace{8\baselineskip}\refstepcounter{articlethm}\label{thm:2}\noindent\textbf{Theorem \thearticlethm.}\par\nopagebreak

\begin{quote}\itshape Fix a text length L and a binary motif m=(m\textsubscript{0},…,m\textsubscript{K−1}) with K$\leq$L and |supp(m)|$\geq$2. Suppose that, for some real scalar bias $\beta$ and some W\textsubscript{2}=(0,0,0,0,w), where w is real, the fifth coordinate of H\textsubscript{1}(x) is the exact positional map of m for every cyclic binary text x of length L. Then\end{quote}

\begin{center}\begin{adjustbox}{max width=\linewidth}$\displaystyle \rho_{r}>0 \text{ if } m_{r}=A, \quad  \rho_{r}<0 \text{ if } m_{r}=B, \quad  \rho_{r}=0 \text{ if } r\notin \operatorname{supp}(m).$\end{adjustbox}\end{center}

\noindent\textbf{Proof.}\par\nopagebreak

The parameters $\rho$=($\rho$\textsubscript{0},$\rho$\textsubscript{1},…,$\rho$\textsubscript{L−1}), $\beta$, and w, where W\textsubscript{2}=(0,0,0,0,w), are the same for every text. They do not depend on the position i.

Write

\begin{center}\begin{adjustbox}{max width=\linewidth}$\displaystyle c_{i}(x)=(a_{i})_{3}-(a_{i})_{4}.$\end{adjustbox}\end{center}

By the assumption of the theorem, the fifth coordinate of H\textsubscript{1}(x) is 1 when the motif starts at i, and 0 otherwise. Since

\begin{center}\begin{adjustbox}{max width=\linewidth}$\displaystyle (H_{1}(x))_{i,5}=w \operatorname{ReLU}(c_{i}(x)+\beta),$\end{adjustbox}\end{center}

we must have w>0. Consequently,

\begin{center}\begin{adjustbox}{max width=\linewidth}$\displaystyle c_{i}(x)+\beta=1/w>0 \quad  \text{ if the motif starts at }i,$\end{adjustbox}\end{center}

\begin{center}\begin{adjustbox}{max width=\linewidth}$\displaystyle c_{i}(x)+\beta\leq0 \quad  \text{ if the motif does not start at }i.$\end{adjustbox}\end{center}

We use these two conditions to determine the possible values of $\rho$.

\subsection*{First, consider a position outside the support of the motif.}

Let r$\notin$supp(m). Take a text x in which the motif starts at position i. Change only the letter at position i+r, leaving every other letter unchanged.

Because position r is not prescribed by the motif, the motif still starts at i. Thus, for both texts,

\begin{center}\begin{adjustbox}{max width=\linewidth}$\displaystyle c_{i}+\beta=1/w.$\end{adjustbox}\end{center}

But changing the letter at i+r changes c\textsubscript{i} by 2$\rho$\textsubscript{r} or by −2$\rho$\textsubscript{r}. Since the value of c\textsubscript{i}+$\beta$ must remain the same, we obtain $\rho$\textsubscript{r}=0. Therefore

\begin{center}\begin{adjustbox}{max width=\linewidth}$\displaystyle \rho_{r}=0 \quad  \text{ for every } r\notin \operatorname{supp}(m).$\end{adjustbox}\end{center}

\subsection*{Now consider a prescribed position of the motif.}

Let r$\in$supp(m). Again take a text x in which the motif starts at i, and change only the letter at position i+r. The motif no longer starts at i. Define

\begin{center}\begin{adjustbox}{max width=\linewidth}$\displaystyle \sigma(A)=1, \quad  \sigma(B)=-1.$\end{adjustbox}\end{center}

Before the change,

\begin{center}\begin{adjustbox}{max width=\linewidth}$\displaystyle c_{i}(x)+\beta=1/w.$\end{adjustbox}\end{center}

The letter at i+r was m\textsubscript{r}. After changing it to the other binary letter, the value of c\textsubscript{i} changes by

\begin{center}\begin{adjustbox}{max width=\linewidth}$\displaystyle -2\rho_{r}\sigma(m_{r}).$\end{adjustbox}\end{center}

The new preactivation must be nonpositive. Hence

\begin{center}\begin{adjustbox}{max width=\linewidth}$\displaystyle 1/w-2\rho_{r}\sigma(m_{r})\leq0,$\end{adjustbox}\end{center}

and therefore

\begin{center}\begin{adjustbox}{max width=\linewidth}$\displaystyle \rho_{r}\sigma(m_{r})\geq1/(2w)>0.$\end{adjustbox}\end{center}

If m\textsubscript{r}=A, then $\sigma$(m\textsubscript{r})=1, so $\rho$\textsubscript{r}>0. If m\textsubscript{r}=B, then $\sigma$(m\textsubscript{r})=−1, so $\rho$\textsubscript{r}<0. Thus the coefficients $\rho$\textsubscript{r} have the required signs on the motif and vanish outside it.

\begin{flushright}$\square$\end{flushright}

Together with the theorem on sufficiency, this gives necessary and sufficient conditions on $\rho$ for this fixed architecture to construct the exact positional map.

\section*{5. Several motifs and several heads}

Let m\textsuperscript{(1)},…,m\textsuperscript{(M)} be fixed binary motifs, each with at least two prescribed positions. Assign one attention head to each motif. We will show that there exists a one-block simplified Transformer with M heads and representation dimension

\begin{center}\begin{adjustbox}{max width=\linewidth}$\displaystyle d=2+3M,$\end{adjustbox}\end{center}

such that each head constructs the exact positional map of its own motif. Indeed, for every head s, take

\begin{center}\begin{adjustbox}{max width=\linewidth}$\displaystyle W_{Q}^{(s)}=W_{K}^{(s)}=0.$\end{adjustbox}\end{center}

The first two coordinates are shared: they encode A and B by e\textsubscript{1} and e\textsubscript{2}. For each head s, we reserve three coordinates that are not used by the other heads:

\begin{center}\begin{adjustbox}{max width=\linewidth}$\displaystyle 3s, \quad  3s+1, \quad  3s+2.$\end{adjustbox}\end{center}

Its value map sends A to e\textsubscript{3s} and B to e\textsubscript{3s+1}. Its positional kernel $\rho$\textsuperscript{(s)} has the required signs on supp(m\textsuperscript{(s)}) and is zero elsewhere.

After attention, coordinates 3s and 3s+1 contain the contributions produced by head s for the letters A and B, respectively. The common FFN has inner dimension M. Its hidden channel s takes the difference between these two coordinates, adds the corresponding bias, applies ReLU, and places the result in coordinate 3s+2. The same proof as above, applied independently to each head, shows that coordinate 3s+2 is the positional map of m\textsuperscript{(s)}.

Thus the M maps are constructed simultaneously. The first two coordinates are shared by all heads. In this construction, each head has two coordinates for its attention contributions and one coordinate for its output map; these coordinates are separate for different heads.

\Needspace{6\baselineskip}\refstepcounter{articlerem}\label{rem:multihead}\noindent\textbf{Remark \thearticlerem.}\par\nopagebreak

\begin{quote}\itshape Note that in the case of several heads, their attention outputs are combined using an output projection $W_O$ before the residual connection.\end{quote}

\section*{6. Learning dynamics}

The preceding theorems describe exact solutions for a fixed architecture. They do not say whether training will find such a solution. In this section, we report observations from numerical experiments with the same one-head, one-block architecture as in the necessity theorem.

The representation dimension is $5$. As in the necessity theorem, we fix
\[
W_Q=W_K=0,\qquad e_1W_V=e_3,\qquad e_2W_V=e_4,
\]
and
\[
W_1=(0,0,1,-1,0)^T,\qquad W_2=(0,0,0,0,w).
\]
The trainable parameters are the positional coefficients
\[
\rho_0,\rho_1,\ldots,\rho_{L-1},
\]
the bias $\beta$, and the scalar output coefficient $w$.

The experiments used cyclic binary texts of length $L=16$. The loss was the mean squared error between the output and the positional map; each optimization step used all $2^{16}$ texts. We used full-batch gradient descent and Adam.

\subsection*{Observations}

For a text $x$ and a position $i$, let $z_i(x)$ denote the input to ReLU, as in Section 2. In the fixed architecture above, $z_i(x)=c_i(x)+\beta$, with $c_i(x)$ as in Section 4.

\noindent\textbf{1. Initialization and step size.}\quad In the runs we examined, the behaviour of training depended on the initial parameters and on the step size. In some cases, Adam reached a solution more readily than ordinary gradient descent. These comparisons concern the particular initializations and learning rates used in our experiments.

\noindent\textbf{2. Approaching a solution.}\quad When a trajectory converges to an exact solution with finite parameters, its limiting coefficients must satisfy the conditions of the necessity theorem: $\rho_r>0$ where the motif requires $A$, $\rho_r<0$ where it requires $B$, and $\rho_r=0$ outside the support of the motif. To describe what can happen before the limit, write
\[
m_0=\min_{r\in\operatorname{supp}(m)}|\rho_r|,\qquad
B=\sum_{r\notin\operatorname{supp}(m)}|\rho_r|.
\]
In some of our convergent runs, the coefficients entered a region in which the motif signs were correct and $m_0>B$, and the output then approached the exact positional map. In runs initialized in this region, we set
\[
P=\sum_{r\in\operatorname{supp}(m)}|\rho_r|,\qquad
\beta=-(P-m_0),\qquad w=\frac{1}{m_0}.
\]
For the initial parameters, $z_i(x)$ was positive at motif starts and negative elsewhere. In the runs examined with gradient-descent step size $0.5$ or Adam step size $0.01$, the coefficients $\rho$ remained in this region at every checked step, and the output approached the exact map.

\noindent\textbf{3. Inactive ReLU.}\quad In some runs that did not reach a solution, the output approached or became zero. If $z_i(x)<0$ for every text and position, all ReLUs are inactive and the model is in a dead region: ordinary gradient descent receives no gradient through the ReLU. In numerical computations, values very close to zero must be interpreted with care.

These observations describe the runs we examined; they do not establish convergence for arbitrary initializations or training parameters.

\section*{7. Acknowledgements}

The author thanks Robert Forchheimer and Eric Setterqvist for useful discussions.

The author gratefully acknowledges ChatGPT (OpenAI, GPT-5.6 Terra Medium and GPT-6.1 Terra Medium) for the joint work on this paper. Through a sustained dialogue, we carried out numerical experiments with trainable Transformers, examined their solutions, and developed the explicit construction. This work led us to formulate and prove necessary and sufficient conditions on the positional coefficients $\rho$ for the fixed architecture.

\Needspace{22\baselineskip}\section*{8. References}

\noindent [1] A. Vaswani, N. Shazeer, N. Parmar et al. \href{https://arxiv.org/abs/1706.03762}{\textit{Attention Is All You Need.}} Advances in Neural Information Processing Systems 30, 2017, 5998--6008.\par

\noindent [2] P. Shaw, J. Uszkoreit, A. Vaswani. \href{https://aclanthology.org/N18-2074/}{\textit{Self-Attention with Relative Position Representations.}} Proceedings of NAACL-HLT, 2018, 464--468.\par

\noindent [3] S. T. Jensen, X. S. Liu, Q. Zhou, J. S. Liu. \href{https://doi.org/10.1214/088342304000000107}{\textit{Computational Discovery of Gene Regulatory Binding Motifs: A Bayesian Perspective.}} Statistical Science 19(1), 2004, 188--204.\par

\noindent [4] Y. Zhang, M. J. Zaki. \href{https://doi.org/10.1186/1748-7188-1-22}{\textit{SMOTIF: efficient structured pattern and profile motif search.}} Algorithms for Molecular Biology 1, 2006, Article 22.\par

\noindent [5] S. Bhattamishra, K. Ahuja, N. Goyal. \href{https://aclanthology.org/2020.emnlp-main.576/}{\textit{On the Ability and Limitations of Transformers to Recognize Formal Languages.}} Proceedings of EMNLP, 2020, 7096--7116.\par

\end{document}